\documentclass[conference]{IEEEtran}
\usepackage{times}
\usepackage[numbers]{natbib}
\usepackage{multicol}
\usepackage{graphicx}
\usepackage{booktabs}
\usepackage{amsmath,amssymb,amsfonts}
\usepackage{multirow}
\usepackage{xcolor}
\usepackage{comment}
\usepackage{capt-of}
\IEEEoverridecommandlockouts
\usepackage[bookmarks=true]{hyperref}
\definecolor{darkgreen}{RGB}{0,153,0}
\hypersetup{pdfauthor={}, pdftitle={WholeDex: Hand Pose as an Interface for Whole-Body Dexterous Interaction Generation from Human Videos}}

\begin{document}
\title{WholeDex: Whole-Body Dexterous Interaction Generation from Human Videos}

\author{
    \IEEEauthorblockN{
        Hok Wai Tsui,
        Yinhuai Wang,
        Ping Tan\textsuperscript{\dag}
    }
    \IEEEauthorblockA{
        The Hong Kong University of Science and Technology\\
        Shenzhen Loop Area Institute (SLAI)\\
        \{hwtsui, yinhuai.wang\}@connect.ust.hk,
        pingtan@ust.hk
    }
    \thanks{\textsuperscript{\dag}Corresponding author.}
}
\IEEEaftertitletext{
    \begin{minipage}{\textwidth}
        \centering
        \includegraphics[width=\textwidth]{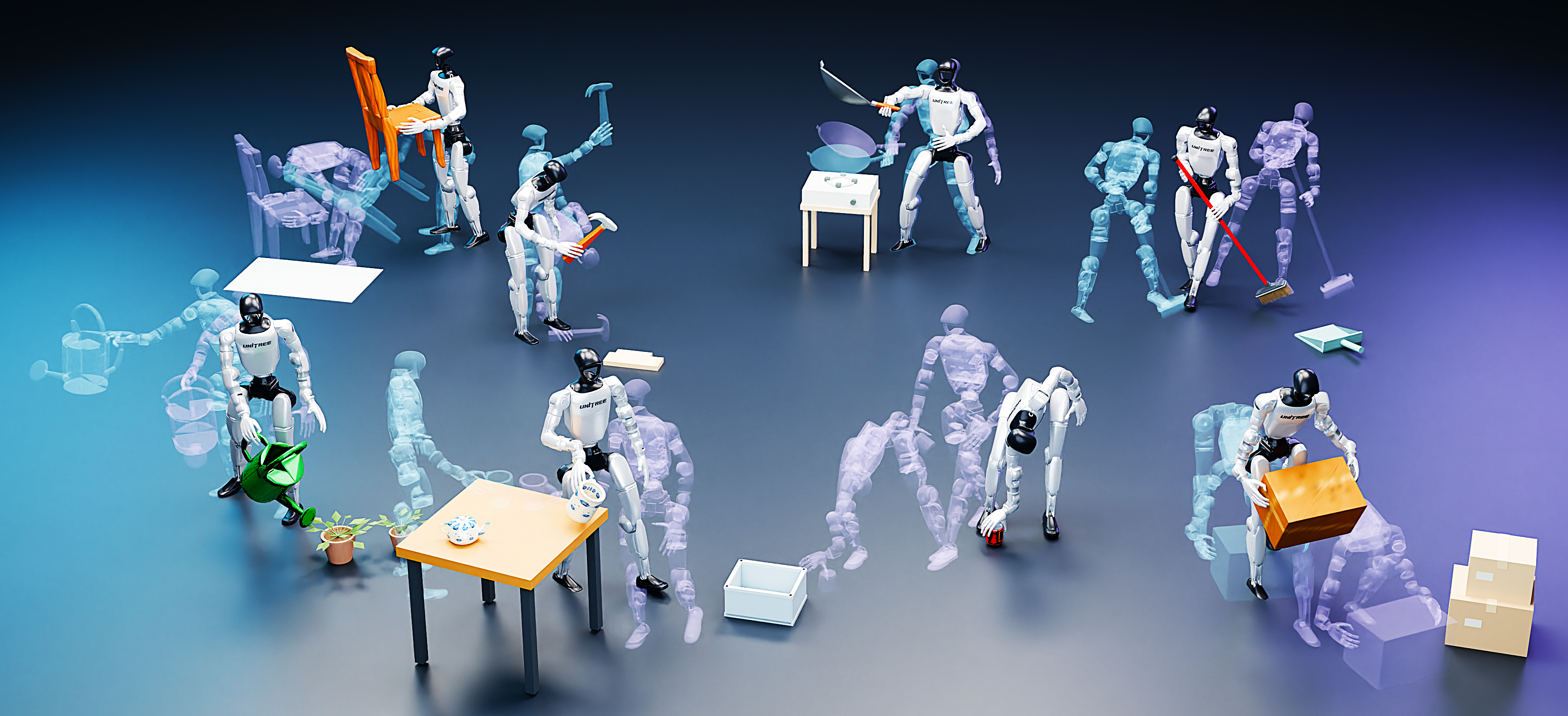}
        \captionof{figure}{\textbf{WholeDex.}
        By composing video-derived whole-body motion
        with independently synthesized robot-specific
        dexterous grasps, \textsc{WholeDex} constructs
        diverse single-hand and bimanual interactions
        without reconstructing object trajectories
        from the source video.}
        \label{fig:teaser}
    \end{minipage}
    \vspace{0.3cm}
}

\maketitle

\begin{abstract}
Monocular human videos capture diverse whole-body
dexterous manipulation behaviors, yet recovering
finger articulation and hand-object geometry remains
challenging due to occlusion and depth ambiguity,
while embodiment differences further complicate
interaction retargeting.
We present \textsc{WholeDex}, a framework that
constructs whole-body dexterous manipulation
references from monocular videos without
reconstructing object trajectories or human
finger articulation.
Our key insight is to exploit grasp geometry
as a bidirectional interface between robot and
object motion. We formalize this relationship as
\emph{Hand-Pose-as-Interface}, where robot hand
poses induce object motion, while object
configurations and grasp constraints guide
whole-body motion adaptation.
By composing independently acquired motion and
grasp priors in the target robot embodiment,
\textsc{WholeDex} preserves demonstrated whole-body
coordination while enabling a single demonstration
to be reused across compatible objects and grasps
for compositional manipulation data generation. Preliminary simulation results on Unitree G1
show that, relative to GRAIL, \textsc{WholeDex}
reduces reference penetration by 76.8\% and
97.7\%, and object-position tracking errors by
96.4\% and 35.8\%, in single-hand and bimanual
manipulation, respectively.
\end{abstract}
\IEEEpeerreviewmaketitle

\section{Introduction}
Human videos offer a scalable source of whole-body
dexterous manipulation demonstrations. Existing
approaches acquire manipulation references by
reconstructing human and object motion from
videos~\cite{GRAIL,CARI4D,DexMan}.
Beyond the challenges of occlusion and depth
ambiguity, even accurate reconstruction does not
necessarily yield robot-compatible interactions,
as human and robot embodiments differ in their
kinematics and grasp geometry.

For manipulation involving sustained grasps,
such as carrying and hammering, much of the
object motion is governed by the coordinated
movement of the body and arms, while the grasp
geometry determines how this movement is
transmitted to the object. This observation motivates an alternative to
reconstructing and retargeting complete
human-object interactions: adapting
demonstrated whole-body motion while constructing
dexterous interaction geometry directly in the
target robot embodiment.
By specifying the hand-object relationship
through independently synthesized dexterous grasps
rather than estimating it from video, we avoid
the need to recover the original object poses
and human finger articulation.

To compose these independently acquired priors, we present
\textsc{WholeDex}, a framework centered on
\emph{Hand-Pose-as-Interface}, which couples
robot and object configurations through
object-relative hand poses. This representation
allows object motion to be constructed from
robot hand kinematics, while object configurations
and concurrent grasp constraints guide robot
motion adaptation. By exploiting these
dependencies, WholeDex constructs object poses
analytically where possible and restricts
numerical refinement to the robot and object
variables associated with the interaction
constraints. 

Preliminary experiments on Unitree G1
demonstrate improved interaction consistency
and downstream reference trackability over
reconstruction-based baselines, along with
compositional object reuse and real-world
execution.

\paragraph{Hypothesis.}
For manipulation involving sustained grasps, we hypothesize that independently acquired whole-body motion and robot-specific dexterous grasps can be reconciled through their geometric dependencies to construct more consistent and trackable interactions than reconstruction-based retargeting, while enabling motion reuse across compatible objects and grasps.

\begin{figure*}[!t]
    \centering
    \includegraphics[width=\textwidth,
        keepaspectratio]
    {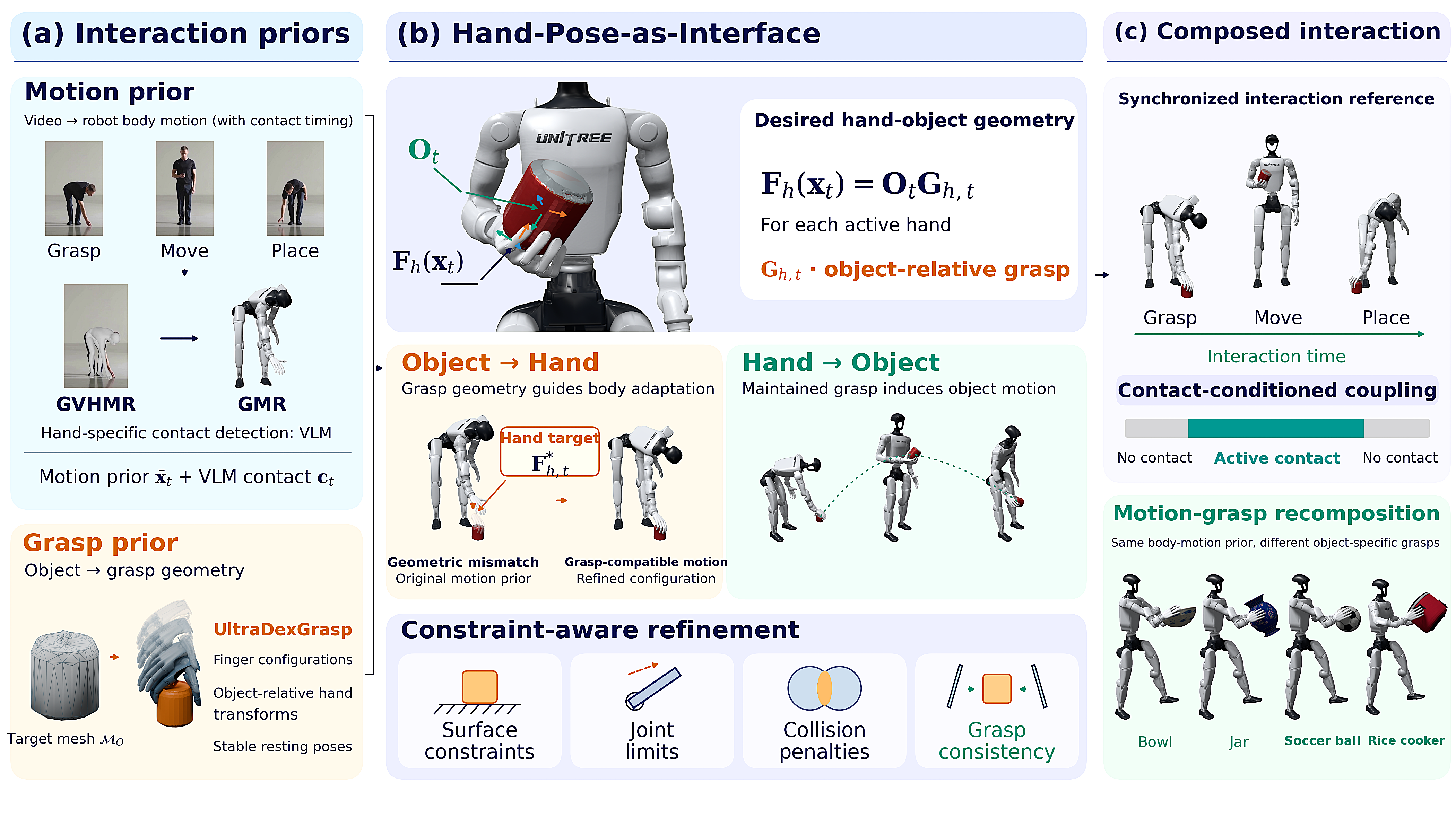}\hfill

    \caption{Overview of \textsc{WholeDex}.
    Video-derived whole-body motion and independently
    synthesized dexterous grasps are composed through
    \emph{Hand-Pose-as-Interface} to reciprocally construct robot and object trajectories
    directly in the target robot embodiment. The illustrated input video is generated using
Wan~\cite{wan}}
    \label{fig:pipeline_stages}
\end{figure*}

\section{Related Work}

\paragraph{Video-driven humanoid manipulation.}
Human videos provide a scalable source of motion
references for
humanoid whole-body control
~\cite{VideoMimic,GenMimic} and object manipulation~\cite{HDMI,Sugar,DexMan}.
Interaction reconstruction from monocular videos,
however, suffers from occlusion and metric-scale
ambiguity~\cite{CARI4D}, particularly when
estimating hand-object relationships during
physical contact.
Recent approaches address reconstruction challenges
through video generation conditioned on 3D object
assets and human-object scenes~\cite{DAViD,DeVI,GRAIL}
and through contact-aware interaction reconstruction
and refinement~\cite{PRISM,GenHOI,4DHOISolver,ReContact}. However, reconstruction alone does not resolve
embodiment-specific grasp incompatibilities. This raises the question of how robot-specific grasp geometry can be incorporated into video-driven whole-body manipulation generation.

\paragraph{Grasp synthesis and manipulation generation.}
Recent approaches generate dexterous manipulation
data by reconstructing and retargeting human-object
interactions~\cite{DexMV, VideoManip,DoAsIDo,OmniHOI,C2Dex, RoboReact, SkillMimic, SkillMimic-V2, PhysHOI}, which remain
challenging to estimate from monocular videos. Contact-aware retargeting methods
~\cite{WEAVE,DexWeave} refine robot configurations
to preserve demonstrated hand-object interactions
along given object trajectories. Beyond direct retargeting, dexterous manipulation
data can be scaled through synthetic trajectory
generation~\cite{HOT} and demonstration-driven
augmentation~\cite{DexMimicGen,InterMimicGen}.
DexImit~\cite{DexImit} integrates robot-specific
grasp synthesis with planning guided by
reconstructed object keyframe poses. Recent approaches also enable whole-body
manipulation conditioned on reference object motion or sparse body and object targets
~\cite{OmniGrasp,WristMimic,MaskedManipulator}.
For grasp-mediated manipulation, demonstrated
whole-body coordination provides motion cues
that, together with robot-specific grasp geometry,
can be exploited to construct object trajectories.
HOWTransfer~\cite{HOWTransfer} avoids explicit object pose tracking by transferring human
grasp intent to parallel-jaw grippers and propagating
grasp hypotheses along recovered wrist trajectories. OmniContact~\cite{OmniContact} generates
whole-body manipulation trajectories by solving
robot configurations from object-centric
contact targets.
Anchor-based interaction synthesis~\cite{HumanX}
constructs whole-body interactions without
reconstructing complete object trajectories,
but requires object-anchor relationships
estimated from reconstructed contact keyframes
or specified manually.
In contrast, we compose video-derived whole-body
motion with independently synthesized dexterous
grasps~\cite{yang2026ultradexgrasp}, exploiting
their articulated finger configurations and
object-relative hand transforms.
These transforms provide interaction constraints
from the outset, allowing robot and object
configurations to be reconciled without
reconstructing even an initial object pose
from video.

\section{Method}
\label{sec:method}
\subsection{Compositional Interaction Priors}
\label{sec:wd_priors}

Given a monocular human video $V=\{I_t\}_{t=1}^{T}$,
a target humanoid $\mathcal R$, and a mesh
$\mathcal M_O$ of a target object that need not
appear in the video, we construct a whole-body
dexterous manipulation reference
\begin{equation}
\mathcal D =
\{(\mathbf x_t,\mathbf q_t^{\mathrm{hand}},
\mathbf O_t,\mathbf c_t)\}_{t=1}^{T'},
\end{equation}
where $\mathbf x_t$ denotes the floating-base and
body configuration, $\mathbf q_t^{\mathrm{hand}}$
the finger configuration, $\mathbf O_t\in SE(3)$
the object pose, and $\mathbf c_t\in\{0,1\}^{2}$
the per-hand contact state.


\paragraph{Motion prior.}
Human motion is estimated using
GVHMR~\cite{gvhmr} and retargeted to the target
humanoid using GMR~\cite{gmr}, yielding
$\bar{\mathcal X}=\{\bar{\mathbf x}_t\}_{t=1}^{T}$.
Hand-specific contact intervals are automatically
identified using a vision-language model~\cite{Qwen3-VL}
and used to determine the grasp acquisition,
transport, and placement phases.

\paragraph{Grasp prior.}
For the target object geometry,
UltraDexGrasp~\cite{yang2026ultradexgrasp}
provides robot-specific finger configurations
$\mathbf q_h^g(s)$, object-relative hand
transforms $\mathbf G_h(s)\in SE(3)$ and stable
object resting poses. Grasp trajectories are temporally aligned with the detected contact intervals, yielding
$\mathbf G_{h,t}$ and the corresponding
finger configurations.

\subsection{Hand-Pose-as-Interface}
\label{sec:wd_composition}
During grasp-mediated manipulation, robot configuration and grasp geometry jointly constrain the spatial configuration of the grasped object. However, independently acquired motion and grasp priors may be incompatible due to supporting surface constraints, bimanual grasps, and body-object collisions. 
We therefore introduce \emph{Hand-Pose-as-Interface}, which couples robot and object motion through their shared hand poses.

Let $\mathbf F_h(\mathbf x_t)\in SE(3)$ denote the world-frame hand pose obtained through robot forward kinematics. We characterize the desired interaction geometry by \begin{equation}
\mathbf F_h(\mathbf x_t)
=
\mathbf O_t\mathbf G_{h,t},
\qquad h\in\mathcal H_t,
\label{eq:interaction_constraint}
\end{equation}
where $\mathcal H_t$ denotes the participating hands determined from the detected contact intervals.

Rearranging Eq.~\eqref{eq:interaction_constraint}
gives two complementary geometric mappings:
\begin{align}
\widehat{\mathbf O}_t^h
&=\mathbf F_h(\mathbf x_t)\mathbf G_{h,t}^{-1},
\label{eq:hand_to_object}\\
\mathbf F_{h,t}^{*}
&=\mathbf O_t\mathbf G_{h,t}.
\label{eq:object_to_hand}
\end{align}

We exploit these mappings according to the
interaction phases inferred from the detected
contact intervals and the applicable geometric
constraints:

\begin{itemize}
    \item \textbf{Hand-to-object construction.}
    Under a maintained rigid grasp, each participating hand induces an object pose via Eq.~\eqref{eq:hand_to_object}, preserving the spatiotemporal structure of demonstrated whole-body motion without needing to independently specify object trajectories.

    \item \textbf{Object-to-hand adaptation.}
    When object configurations are constrained
    by supporting surfaces, such as the floor
    or a tabletop, Eq.~\eqref{eq:object_to_hand}
    determines hand targets for grasp acquisition and placement.
\end{itemize}

While these mappings enable direct geometric
construction, bimanual grasps introduce
additional constraints on the relative hand
configuration. Eliminating the object pose from
Eq.~\eqref{eq:interaction_constraint} yields
\begin{equation}
\mathbf F_i(\mathbf x_t)^{-1}
\mathbf F_j(\mathbf x_t)
=
\mathbf G_{i,t}^{-1}\mathbf G_{j,t},
\qquad i,j\in\mathcal H_t.
\label{eq:relative_grasp_consistency}
\end{equation}

Together with robot kinematic limits and
environmental constraints, the hand-object
relationship defines the ideal compatibility set
\begin{equation}
\mathcal C_t =
\left\{
(\mathbf x,\mathbf O)
\;\middle|\;
\begin{aligned}
&\mathbf F_h(\mathbf x)=\mathbf O\mathbf G_{h,t},
\quad \forall h\in\mathcal H_t,\\
&\mathbf x\in\mathcal Q,\quad
\mathbf O\in\mathcal S_t,\\
&d_{\mathrm{clear}}(\mathbf x,\mathbf O)\geq 0
\end{aligned}
\right\},
\label{eq:compatibility_set}
\end{equation}
where $\mathcal Q$ denotes kinematically admissible
robot configurations, $\mathcal S_t$ admissible object
poses under applicable supporting surface constraints, and
$d_{\mathrm{clear}}$ clearance between unintended
collision geometries.

Interaction composition can thus be formulated as finding a compatible configuration while minimizing deviations from the motion prior:
\begin{equation}
\min_{(\mathbf x_t,\mathbf O_t)\in\mathcal C_t}
d_{\mathrm{motion}}(\mathbf x_t,\bar{\mathbf x}_t),
\label{eq:interaction_formulation}
\end{equation}
where $d_{\mathrm{motion}}$ measures deviation from the reference body configuration.

\subsection{Grasp-Conditioned Motion Composition}
\label{sec:wd_retarget}
The geometric dependencies established above allow us to construct nominal object configurations
from the motion prior and restrict numerical refinement to variables associated with unresolved
interaction constraints.
\paragraph{Analytical object pose construction.}
Independently acquired motion and grasp priors
may be incompatible with supporting surface
constraints or induce inconsistent object poses
across participating hands. We therefore adopt a unified formulation
for nominal object pose construction,
irrespective of the number of participating hands.
Let $\mathbf G_h=(\mathbf Q_h,\mathbf g_h)$
denote the maintained grasp transform, where
$\mathbf Q_h\in SO(3)$ and $\mathbf g_h\in\mathbb R^3$
represent its rotation and translation, respectively.
For each participating hand $h\in\mathcal H_t$,
the object orientation is inferred as
$\widehat{\mathbf R}_{O,t}^{h}
=\mathbf R(\mathbf F_h(\bar{\mathbf x}_t))
\mathbf Q_h^\top$.
We obtain the nominal object orientation
$\bar{\mathbf R}_{O,t}$ through sign-consistent
quaternion averaging. Given this orientation,
we minimize the squared discrepancies between
the reference and object-induced hand positions,
yielding the closed-form translation
\begin{equation}
\bar{\mathbf p}_{O,t}
=
\frac{1}{|\mathcal H_t|}
\sum_{h\in\mathcal H_t}
\left[
\mathbf p(\mathbf F_h(\bar{\mathbf x}_t))
-\bar{\mathbf R}_{O,t}\mathbf g_h
\right],
\label{eq:object_translation}
\end{equation}
where $\mathbf R(\cdot)$ and $\mathbf p(\cdot)$
extract the rotation and translation components
of a rigid transform, respectively.
Without supporting surface constraints, this formulation reduces to
Eq.~\eqref{eq:hand_to_object} for a single participating hand and provides a common
object pose estimate under bimanual
grasp constraints. When supporting surface constraints are active,
as inferred from interaction phases, we further
reduce the object configuration space: a stable
resting pose on a horizontal surface fixes height
and tilt, leaving only planar translation and yaw
to fit the reference hand poses.

\paragraph{Geometrically coupled refinement.}
Starting from the constructed object poses,
we refine robot and object configurations via bound-constrained
nonlinear least squares,
reducing discrepancies between robot hand poses
and grasp targets in Eq.~\eqref{eq:object_to_hand}
while minimizing deviation from reference
whole-body motion. 

For surface-constrained object poses, prescribed
grasp geometry guides adaptation of the floating
base and selected body joints.
During bimanual transport, when the nominal configuration
fails to satisfy interaction constraints, we jointly
refine the participating arm joints and object
orientation while preserving the nominal grasp
center $\mathbf g_c$:
\begin{align}
\mathbf R_{O,t}
&=\bar{\mathbf R}_{O,t}
\operatorname{Exp}(\boldsymbol\omega_t),\\
\mathbf p_{O,t}
&=\bar{\mathbf p}_{O,t}
+(\bar{\mathbf R}_{O,t}-\mathbf R_{O,t})
\mathbf g_c,
\end{align}
where $\boldsymbol\omega_t$ denotes the object
orientation correction and
$\mathbf g_c=|\mathcal H_t|^{-1}
\sum_{h\in\mathcal H_t}\mathbf g_h$ denotes
the grasp center in the object frame.
This parameterization preserves the world-frame
grasp center induced by the reference motion
while allowing object orientation adaptation,
thereby eliminating independent object
translation variables from the coupled
refinement.

With the object translation determined
analytically, robot and object configurations
are refined using the applicable terms of
the following objective:
\begin{equation}
\begin{aligned}
\min_{\mathbf l_t\leq\mathbf z_t\leq\mathbf u_t}
\quad&
\sum_{h\in\mathcal A_t}
d_{\mathrm{pose}}^2
\left(
\mathbf F_h(\mathbf x_t),
\mathbf F_{h,t}^{*}
\right)\\
&+\lambda_m E_{\mathrm{motion}}
+\lambda_f E_{\mathrm{foot}}\\
&+\lambda_\tau E_{\mathrm{temporal}}
+\lambda_c E_{\mathrm{collision}}
+\lambda_o\|\boldsymbol\omega_t\|^2,
\end{aligned}
\label{eq:composition_objective}
\end{equation}
where $\mathcal A_t$ denotes hands with tracking
targets and $d_{\mathrm{pose}}$ measures weighted
translational and rotational discrepancies.
The remaining terms penalize reference motion
and foot-pose deviations, temporal discontinuities,
insufficient collision clearance, and object
orientation corrections.

The selected configuration variables $\mathbf z_t$
are bounded by $\mathbf l_t$ and $\mathbf u_t$
to enforce joint limits and restrict object
orientation corrections. During coupled refinement,
hand targets $\mathbf F_{h,t}^{*}$ are recomputed
from the updated object pose via
Eq.~\eqref{eq:object_to_hand}.
Transport configurations meeting grasp alignment,
clearance, joint-limit, and temporal criteria
bypass further numerical refinement.

\paragraph{Interaction continuity.}
Since refined hand poses may deviate from
the prescribed grasp targets, we initialize
attachment transforms from the realized
hand-object configurations at grasp establishment:
\begin{equation}
\widetilde{\mathbf G}_h =
\mathbf O_{t_g}^{-1}\mathbf F_h(\mathbf x_{t_g}),
\end{equation}
where $t_g$ denotes the grasp establishment frame.
To preserve object pose continuity, we blend
between carried and resting configurations
and adaptively insert intermediate frames.
During hand-driven transport, inserted object
poses are recomputed from robot kinematics
and maintained grasp transforms.

\section{Preliminary Evaluation}
While supporting both captured and generated
human videos, we use Wan-generated
videos~\cite{wan} for quantitative evaluation
to investigate scalable interaction generation.
We evaluate $30$ single-hand and $30$ bimanual
sequences on Unitree G1 with Inspire dexterous
hands using a common BeyondMimic-based RL
tracking framework~\cite{BeyondMimic} and
matched training configurations.
For GRAIL~\cite{GRAIL}, we retain its generated
robot body motion and retarget its SMPL-X~\cite{SMPLX} fingers;
for CARI4D~\cite{CARI4D}, we retarget body and
WiLoR~\cite{WiLoR} finger motion using GMR.
Both baselines retain their reconstructed object
trajectories.

\paragraph{Metrics.} Penetration is the percentage of robot mesh vertices inside the object, averaged over the reference. Contact preservation is the percentage of labeled interaction frames with the intended hands within 1\,cm of the object surface (both hands for bimanual contact). Object smoothness is the mean magnitude of second-order temporal differences of object surface vertices. Downstream mean joint-position error (MJPE) and object translation/rotation errors measure deviations from each method's own reference during policy rollouts. 

\begin{table*}[!htpb]
\centering
\caption{
Comparison of generated interaction reference quality
and downstream policy tracking. Values are mean $\pm$ standard
deviation over motions.
$\downarrow$ lower is better;
$\uparrow$ higher is better.
}
\label{tab:benchmark}

\resizebox{\textwidth}{!}{%

\begin{tabular}{l ccc ccc}
\toprule

& \multicolumn{3}{c}{
    \textbf{Reference Interaction Quality}
}
& \multicolumn{3}{c}{
    \textbf{Downstream Policy Tracking}
} \\

\cmidrule(lr){2-4}
\cmidrule(lr){5-7}

\textbf{Method}
& Pen. (\%) $\downarrow$
& Contact Pres. (\%) $\uparrow$
& Obj. Smo. (mm/frame$^2$) $\downarrow$
& MJPE (mm) $\downarrow$
& $E_{o,\mathrm{pos}}$ (mm) $\downarrow$
& $E_{o,\mathrm{rot}}$ ($^\circ$) $\downarrow$ \\

\midrule
\multicolumn{7}{l}{
    \textit{Single-hand small object manipulation}
} \\
\midrule

GRAIL~\cite{GRAIL}
& $0.703 \pm 0.411$
& $93.95 \pm 5.52$
& $4.35 \pm 1.41$
& $54.98 \pm 6.22$
& $641.20 \pm 128.77$
& $46.01 \pm 27.09$ \\

CARI4D-GMR~\cite{CARI4D}
& $0.347 \pm 0.446$
& $8.55 \pm 11.80$
& $6.44 \pm 2.85$
& $428.88 \pm 299.23$
& $903.69 \pm 250.46$
& $120.32 \pm 17.75$ \\

\textbf{WholeDex (Ours)}
& $\mathbf{0.163 \pm 0.094}$
& $\mathbf{100.00 \pm 0.00}$
& $3.73 \pm 1.27$
& $\mathbf{34.94 \pm 3.96}$
& $23.36 \pm 5.70$
& $\mathbf{4.14 \pm 1.32}$ \\

\textbf{WholeDex (object swap)}
& $0.326 \pm 0.128$
& $\mathbf{100.00 \pm 0.00}$
& $\mathbf{3.65 \pm 1.30}$
& $41.87 \pm 5.25$
& $\mathbf{22.96 \pm 4.09}$
& $6.28 \pm 3.77$ \\

\midrule
\multicolumn{7}{l}{
    \textit{Bimanual large object manipulation}
} \\
\midrule

GRAIL~\cite{GRAIL}
& $4.147 \pm 1.393$
& $98.24 \pm 1.21$
& $\mathbf{3.23 \pm 0.52}$
& $48.95 \pm 10.83$
& $33.82 \pm 5.24$
& $3.78 \pm 0.90$ \\

CARI4D-GMR~\cite{CARI4D}
& $38.489 \pm 12.918$
& $32.78 \pm 28.45$
& $5.55 \pm 2.30$
& $98.18 \pm 16.34$
& $321.32 \pm 106.78$
& $16.94 \pm 5.72$ \\

\textbf{WholeDex (Ours)}
& $\mathbf{0.096 \pm 0.124}$
& $99.92 \pm 0.40$
& $4.56 \pm 2.41$
& $31.10 \pm 4.01$
& $21.72 \pm 5.39$
& $3.26 \pm 0.82$ \\

\textbf{WholeDex (object swap)}
& $0.317 \pm 0.070$
& $\mathbf{100.00 \pm 0.00}$
& $6.44 \pm 2.85$
& $\mathbf{28.07 \pm 9.71}$
& $\mathbf{20.68 \pm 9.60}$
& $\mathbf{2.90 \pm 2.05}$ \\
\bottomrule
\end{tabular}%
}
\end{table*}

\begin{table*}[!t]
\centering
\caption{
Ablation study of \textsc{WholeDex}.
All metrics are reported as mean $\pm$
standard deviation.
}
\label{tab:ablation}

\resizebox{\linewidth}{!}{%
\begin{tabular}{lcccccc}
\toprule
& \multicolumn{2}{c}{\textbf{Interaction Quality}}
& \multicolumn{4}{c}{\textbf{Downstream Tracking}} \\
\cmidrule(lr){2-3}
\cmidrule(lr){4-7}

\textbf{Variant}
& Pen. Ratio (\%) $\downarrow$
& Contact Pres. (\%) $\uparrow$
& $E_{o,\mathrm{pos}}$ (mm) $\downarrow$
& $E_{h,\mathrm{pos}}$ (mm) $\downarrow$
& $E_{o,\mathrm{rot}}$ ($^\circ$) $\downarrow$
& $E_{h,\mathrm{rot}}$ ($^\circ$) $\downarrow$ \\
\midrule

\textsc{WholeDex}
& $0.206 \pm 0.166$
& $\mathbf{100.00 \pm 0.00}$
& $23.54 \pm 6.56$
& $\mathbf{35.85 \pm 4.43}$
& $4.25 \pm 1.40$
& $\mathbf{22.73 \pm 2.04}$ \\

w/o grasp synthesis
& $1.345 \pm 0.473$
& $\mathbf{100.00 \pm 0.00}$
& $\mathbf{21.34 \pm 6.65}$
& $36.07 \pm 2.34$
& $\mathbf{3.23 \pm 1.18}$
& $27.85 \pm 1.50$ \\

w/ reconstructed object motion
& $0.000 \pm 0.000^{\dagger}$
& $0.00 \pm 0.00^{\dagger}$
& $776.14 \pm 153.42$
& $405.14 \pm 200.26$
& $114.41 \pm 18.90$
& $58.10 \pm 15.48$  \\

\bottomrule
\end{tabular}%
}

\vspace{2pt}
\parbox{\linewidth}{%
\footnotesize
$^{\dagger}$ Zero penetration reflects substantial
robot-object separation rather than valid interaction.
}
\end{table*}

\begin{figure}[!t]
    \centering
    \includegraphics[width=\linewidth]
    {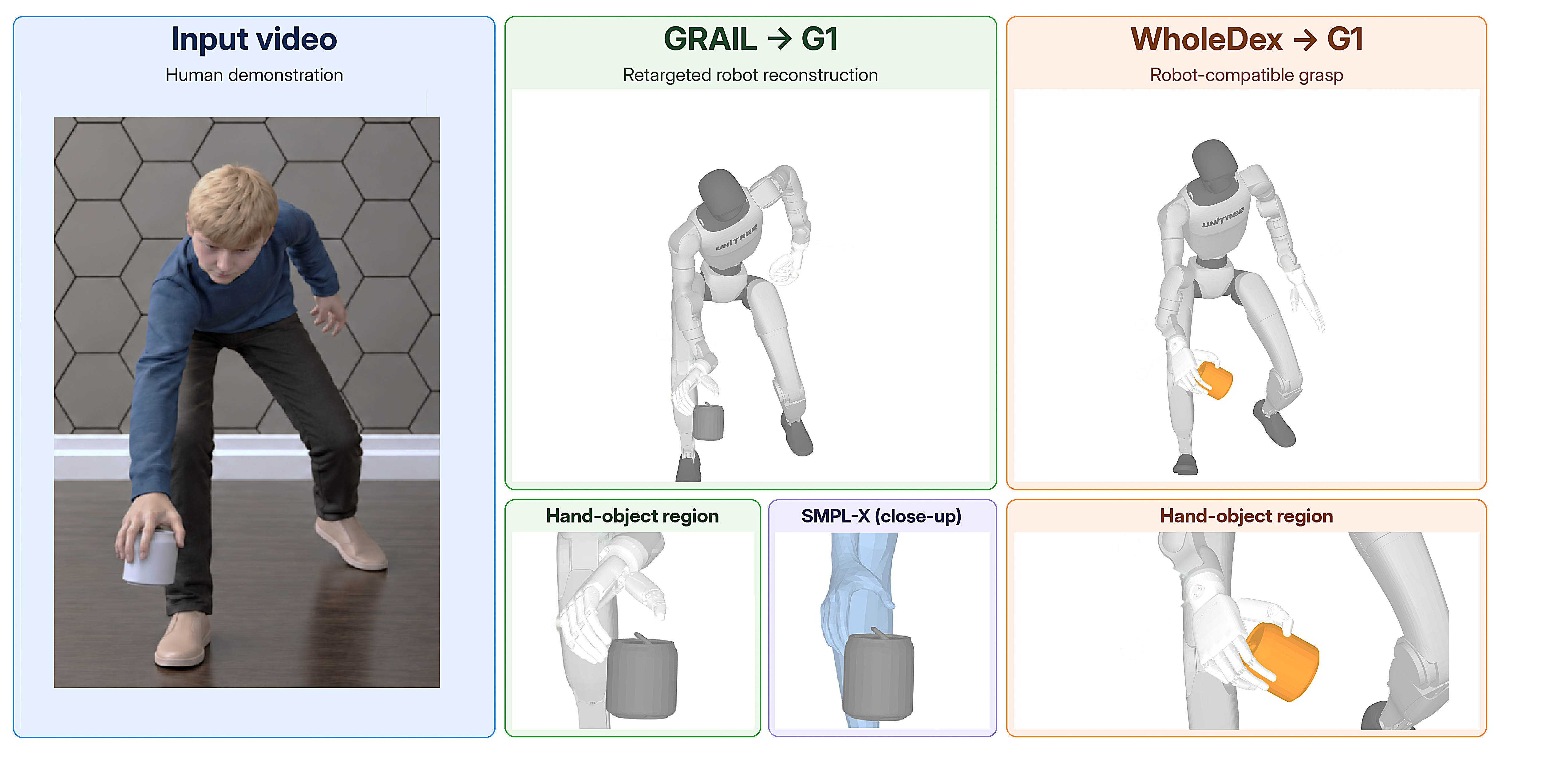}
    \caption{\textbf{Qualitative comparison with GRAIL.}
    Reconstruction-based retargeting can lead to
    hand-object misalignment, whereas
    \textsc{WholeDex} constructs interactions
    directly in the target robot embodiment
    using synthesized dexterous grasps.}
    \label{fig:qualitative_comparison}
\end{figure}

\paragraph{Interaction quality and trackability.} Table~\ref{tab:benchmark} shows that GRAIL
preserves contact but exhibits large single-hand
object tracking errors and substantial bimanual
penetration. CARI4D-GMR exhibits poor contact
preservation and particularly severe bimanual penetration. \textsc{WholeDex} achieves near-complete
contact preservation with substantially lower
penetration than both baselines, despite object
smoothness not improving uniformly. Figure~\ref{fig:qualitative_comparison}
illustrates improved hand-object alignment
over GRAIL through robot-specific grasp geometry. All \textsc{WholeDex} configurations, including
object swaps, achieve mean object-position
tracking errors below 2.4\,cm.

\paragraph{Ablations.} Table~\ref{tab:ablation} shows that replacing
synthesized grasps with WiLoR-retargeted fingers
increases penetration from 0.206\% to 1.345\%,
while using FoundationPose~\cite{FoundationPose} object trajectories leads to substantial hand-object separation.
To further assess the interaction construction
procedure, a controlled transport ablation on five matched
bimanual sequences shows that shared-object
construction with fixed-object IK reduces mean
grasp-position error from over 36\,mm under
single-hand attachment with IK to 2.79\,mm.
Coupled refinement further improves grasp alignment
to 0.91\,mm while better preserving the reference
arm motion across all five sequences.

\begin{figure*}[!t]
    \centering
    \includegraphics[
        width=\textwidth,
        height=0.95\textheight,
        keepaspectratio
    ]{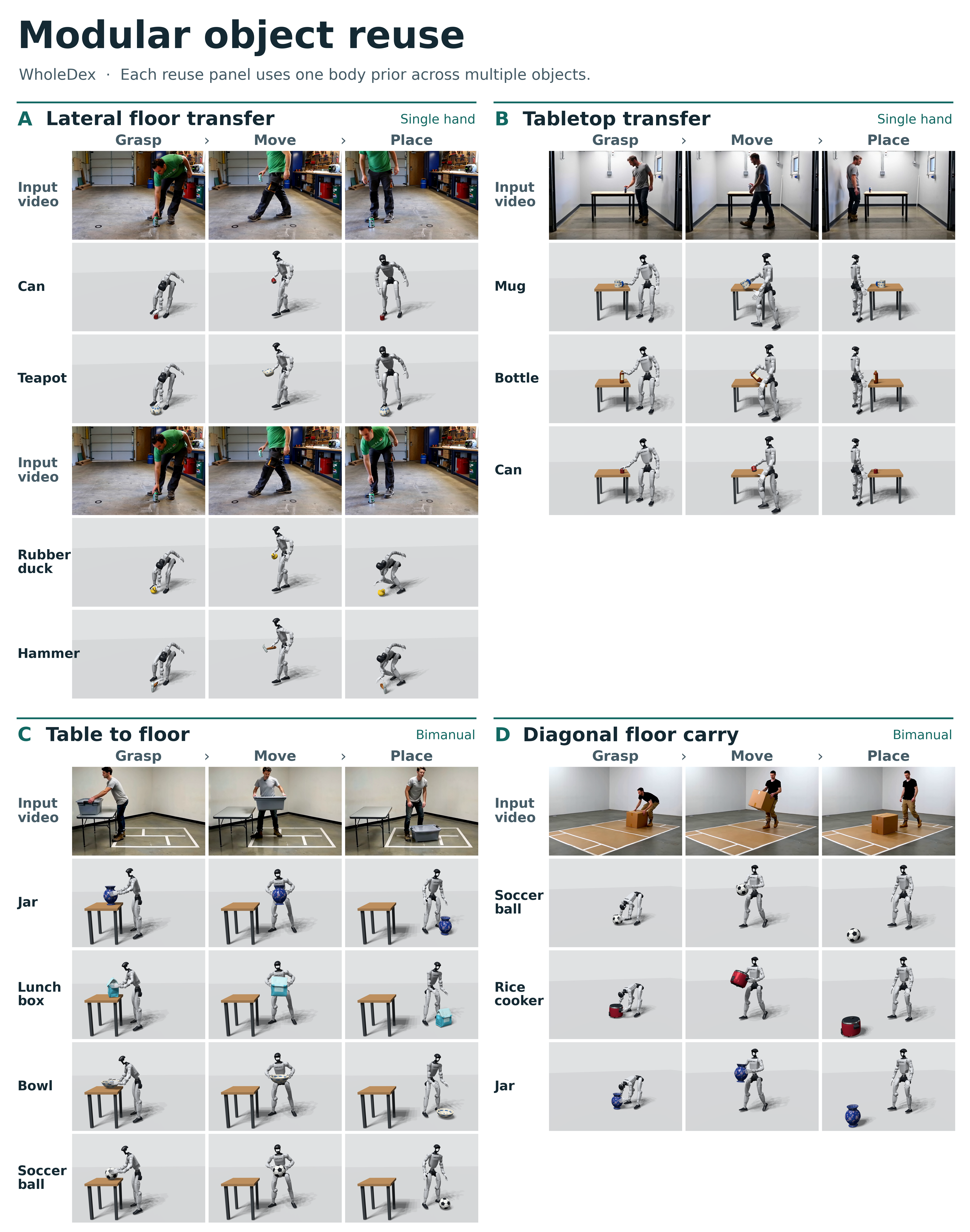}
    \caption{\textbf{Compositional interaction generation.}
    Each video-derived motion prior is recomposed
    with compatible objects and robot-specific
    dexterous grasps without repeating
    human-motion estimation.}
    \label{fig:object_swaps}
\end{figure*}
\subsection{Compositional Interaction Generation}
\label{sec:object_reuse}

To evaluate compositional reuse, we retain the
video-derived motion and contact annotations
while substituting object geometries and their
corresponding robot-specific grasp trajectories.
As shown in Fig.~\ref{fig:object_swaps},
\textsc{WholeDex} constructs the associated object
motion and adapts the robot configuration without
repeating human-motion estimation.

\subsection{Sim-to-Real Transfer}
\label{sec:sim2real}

\begin{figure}[!htpb]
    \centering
    \includegraphics[width=\linewidth]{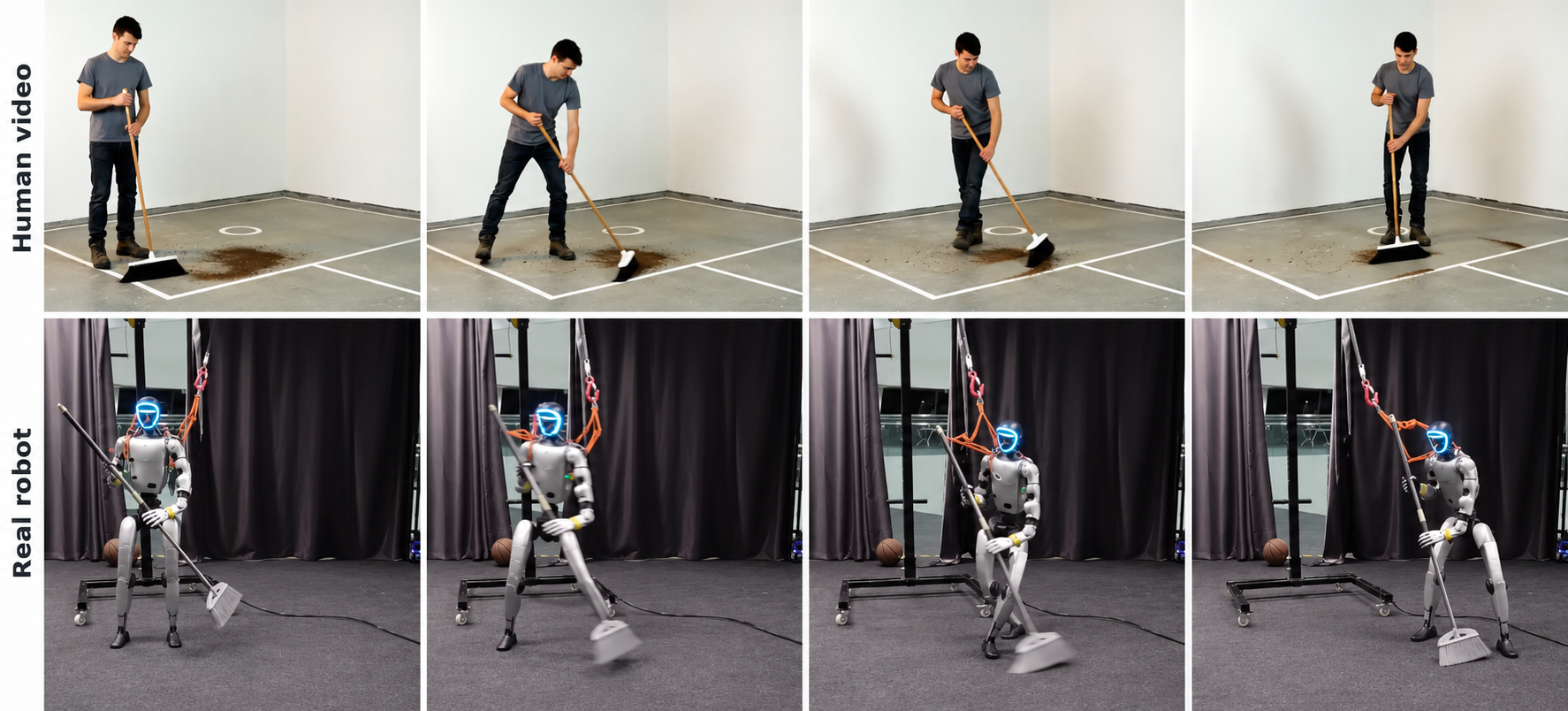}
    \caption{\textbf{Real-world execution.}
    Bimanual sweeping on a Unitree G1 humanoid
    equipped with BrainCo dexterous hands.
    Top: input human demonstration.
    Bottom: physical robot execution.}
    \label{fig:real_exp}
\end{figure}

For real-world evaluation, we generate interaction
references for Unitree G1 with BrainCo dexterous
hands and deploy the corresponding tracking policy.
Figure~\ref{fig:real_exp} demonstrates bimanual
sweeping involving locomotion, whole-body
coordination, and sustained grasping.

\subsection{Generation time.}
Given precomputed motion and grasp priors,
\textsc{WholeDex} generates successful
single-hand and bimanual interaction references
in $146.50 \pm 61.87$\,s and
$257.66 \pm 99.93$\,s, respectively.
Analytical object pose construction averages
less than one second, with numerical refinement
dominating runtime.

\section{Conclusion}
WholeDex constructs grasp-mediated humanoid interaction references in the target robot embodiment using video-derived motion and independently synthesized grasps. Preliminary results support improved consistency and trackability over reconstruction-based references.

\bibliographystyle{plainnat}
\bibliography{references}

\begin{thebibliography}{43}
\providecommand{\natexlab}[1]{#1}
\providecommand{\url}[1]{\texttt{#1}}
\expandafter\ifx\csname urlstyle\endcsname\relax
  \providecommand{\doi}[1]{doi: #1}\else
  \providecommand{\doi}{doi: \begingroup \urlstyle{rm}\Url}\fi

\bibitem[Allshire et~al.(2025)Allshire, Choi, Zhang, McAllister, Zhang, Kim, Darrell, Abbeel, Malik, and Kanazawa]{VideoMimic}
Arthur Allshire, Hongsuk Choi, Junyi Zhang, David McAllister, Anthony Zhang, Chung~Min Kim, Trevor Darrell, Pieter Abbeel, Jitendra Malik, and Angjoo Kanazawa.
\newblock Visual imitation enables contextual humanoid control.
\newblock In \emph{Conference on Robot Learning (CoRL)}, 2025.

\bibitem[Araujo et~al.(2026)Araujo, Ze, Xu, Wu, and Liu]{gmr}
Joao~Pedro Araujo, Yanjie Ze, Pei Xu, Jiajun Wu, and C.~Karen Liu.
\newblock Retargeting matters: General motion retargeting for humanoid motion tracking.
\newblock In \emph{Proc. IEEE Int. Conf. on Robotics and Automation (ICRA)}, 2026.

\bibitem[Bai et~al.(2025)Bai, Cai, Chen, Chen, Chen, Cheng, Deng, Ding, Gao, Ge, et~al.]{Qwen3-VL}
Shuai Bai, Yuxuan Cai, Ruizhe Chen, Keqin Chen, Xionghui Chen, Zesen Cheng, Lianghao Deng, Wei Ding, Chang Gao, Chunjiang Ge, et~al.
\newblock {Qwen3-VL} technical report.
\newblock \emph{arXiv preprint arXiv:2511.21631}, 2025.

\bibitem[Bi et~al.(2026)Bi, Zhang, Zhao, Cao, Luo, Zhang, Xu, Geng, Li, Luo, and Ma]{GenHOI}
Zhihai Bi, Qiang Zhang, Guoyang Zhao, Jiahang Cao, Xueyin Luo, Yushan Zhang, Jinglan Xu, Ruoyu Geng, Yulin Li, Andrew~F. Luo, and Jun Ma.
\newblock Genhoi: Contact-aware humanoid-object interaction by imitating generated videos without task-specific training.
\newblock \emph{arXiv preprint arXiv:2606.12995}, 2026.

\bibitem[Cao et~al.(2026)Cao, Wu, Cui, Xu, Pei, Chen, and Xu]{WEAVE}
Liu Cao, Xingze Wu, Jingzhi Cui, Botian Xu, Mingzhi Pei, Ruoqu Chen, and Mengdi Xu.
\newblock {Weave}: Learning whole-body dexterous loco-manipulation from human-object interactions.
\newblock \emph{arXiv preprint arXiv:2609.16683}, 2026.

\bibitem[Chen et~al.(2026)Chen, Dong, Wu, Wang, Jangir, Niu, Ye, Bharadhwaj, Erickson, and Ichnowski]{VideoManip}
Hongyi Chen, Tony Dong, Tiancheng Wu, Liquan Wang, Yash Jangir, Yaru Niu, Yufei Ye, Homanga Bharadhwaj, Zackory Erickson, and Jeffrey Ichnowski.
\newblock Dexterous manipulation policies from rgb human videos via 3d hand-object trajectory reconstruction.
\newblock \emph{arXiv preprint arXiv:2602.09013}, 2026.

\bibitem[Gu et~al.(2026)Gu, Liu, Zhu, and Hayashibe]{ReContact}
Zhongkai Gu, Yang Liu, Wei Zhu, and Mitsuhiro Hayashibe.
\newblock Recontact: Reconstruct and retarget human contacts from video for contact-rich humanoid manipulation.
\newblock \emph{arXiv preprint arXiv:2611.02968}, 2026.

\bibitem[He et~al.(2026)He, Wang, Yue, Teng, Wang, and Liu]{RoboReact}
Shuliang He, Shuai Wang, Bo~Yue, Junchi Teng, Changyu Wang, and Guiliang Liu.
\newblock Roboreact: Agentic skill distillation from generated egocentric videos for generalizable whole-body manipulation.
\newblock \emph{arXiv preprint arXiv:2608.03387}, 2026.

\bibitem[Hsieh et~al.(2025)Hsieh, Tu, Hung, and Ke]{DexMan}
Jhen Hsieh, Kuan-Hsun Tu, Kuo-Han Hung, and Tsung-Wei Ke.
\newblock Dexman: Learning bimanual dexterous manipulation from human and generated videos.
\newblock \emph{arXiv preprint arXiv:2510.08475}, 2025.

\bibitem[Jiang et~al.(2025)Jiang, Xie, Lin, Xu, Wan, Mandlekar, Fan, and Zhu]{DexMimicGen}
Zhenyu Jiang, Yuqi Xie, Kevin Lin, Zhenjia Xu, Weikang Wan, Ajay Mandlekar, Linxi Fan, and Yuke Zhu.
\newblock Dexmimicgen: Automated data generation for bimanual dexterous manipulation via imitation learning.
\newblock In \emph{Proc. IEEE Int. Conf. on Robotics and Automation (ICRA)}, 2025.
\newblock \doi{10.1109/ICRA55743.2025.11127809}.

\bibitem[Kim et~al.(2025)Kim, Baik, and Joo]{DAViD}
Hyeonwoo Kim, Sangwon Baik, and Hanbyul Joo.
\newblock {DAViD}: Modeling dynamic affordance of 3d objects using pre-trained video diffusion models.
\newblock In \emph{Proc. IEEE/CVF Int. Conf. on Computer Vision (ICCV)}, pages 10330--10341, 2025.

\bibitem[Kim et~al.(2026)Kim, Kim, Cho, and Joo]{DeVI}
Hyeonwoo Kim, Jeonghwan Kim, Kyungwon Cho, and Hanbyul Joo.
\newblock Devi: Physics-based dexterous human-object interaction via synthetic video imitation.
\newblock \emph{arXiv preprint arXiv:2604.20841v1}, 2026.

\bibitem[Liao et~al.(2026)Liao, Truong, Huang, Gao, Tevet, Sreenath, and Liu]{BeyondMimic}
Qiayuan Liao, Takara~E. Truong, Xiaoyu Huang, Yuman Gao, Guy Tevet, Koushil Sreenath, and C.~Karen Liu.
\newblock {BeyondMimic}: From motion tracking to versatile humanoid control via guided diffusion.
\newblock \emph{Science Robotics}, 11\penalty0 (117):\penalty0 eadx8924, 2026.
\newblock \doi{10.1126/scirobotics.adx8924}.

\bibitem[Luo et~al.(2024)Luo, Cao, Christen, Winkler, Kitani, and Xu]{OmniGrasp}
Zhengyi Luo, Jinkun Cao, Sammy Christen, Alexander Winkler, Kris Kitani, and Weipeng Xu.
\newblock {Omnigrasp}: Grasping diverse objects with simulated humanoids.
\newblock In \emph{Advances in Neural Information Processing Systems (NeurIPS)}, volume~37, pages 2161--2184, 2024.

\bibitem[Mao et~al.(2026)Mao, Shao, Wang, Liu, Wang, Wu, and Mu]{OmniHOI}
Ting Mao, Yanming Shao, Ziheng Wang, Haoyu Liu, Yiqun Wang, Xuanye Wu, and Yao Mu.
\newblock Omnihoi: Dexterous hand-object interaction from monocular human video.
\newblock \emph{arXiv preprint arXiv:2610.10855}, 2026.

\bibitem[Mu et~al.(2026)Mu, Yang, Bao, Bae, Wei, Xu, Li, Xu, and Pang]{DexImit}
Juncheng Mu, Sizhe Yang, Yiming Bao, Hojin Bae, Tianming Wei, Linning Xu, Boyi Li, Huazhe Xu, and Jiangmiao Pang.
\newblock {DexImit: Learning Bimanual Dexterous Manipulation from Monocular Human Videos}.
\newblock In \emph{Proceedings of Robotics: Science and Systems}, Sydney, Australia, July 2026.
\newblock \doi{10.15607/RSS.2026.XXII.003}.

\bibitem[Ni et~al.(2025)Ni, Wang, Lin, Bar, LeCun, Darrell, Malik, and Herzig]{GenMimic}
James Ni, Zekai Wang, Wei Lin, Amir Bar, Yann LeCun, Trevor Darrell, Jitendra Malik, and Roei Herzig.
\newblock From generated human videos to physically plausible robot trajectories.
\newblock \emph{arXiv preprint arXiv:2512.05094}, 2025.

\bibitem[Paliwal et~al.(2026)Paliwal, Etukuru, Liang, Abbeel, Shafiullah, and Malik]{DoAsIDo}
Bhawna Paliwal, Haritheja Etukuru, William Liang, Pieter Abbeel, Nur Muhammad~Mahi Shafiullah, and Jitendra Malik.
\newblock Do as i do: Dexterous manipulation data from everyday human videos.
\newblock \emph{arXiv preprint arXiv:2606.19333}, 2026.

\bibitem[Pavlakos et~al.(2019)Pavlakos, Choutas, Ghorbani, Bolkart, Osman, Tzionas, and Black]{SMPLX}
Georgios Pavlakos, Vasileios Choutas, Nima Ghorbani, Timo Bolkart, Ahmed A.~A. Osman, Dimitrios Tzionas, and Michael~J. Black.
\newblock Expressive body capture: {3D} hands, face, and body from a single image.
\newblock In \emph{Proceedings IEEE Conf. on Computer Vision and Pattern Recognition (CVPR)}, pages 10975--10985, 2019.

\bibitem[Potamias et~al.(2025)Potamias, Zhang, Deng, and Zafeiriou]{WiLoR}
Rolandos~Alexandros Potamias, Jinglei Zhang, Jiankang Deng, and Stefanos Zafeiriou.
\newblock {WiLoR}: End-to-end 3d hand localization and reconstruction in-the-wild.
\newblock In \emph{Proceedings of the IEEE/CVF Conference on Computer Vision and Pattern Recognition (CVPR)}, pages 12242--12254, June 2025.

\bibitem[Qin et~al.(2022)Qin, Wu, Liu, Jiang, Yang, Fu, and Wang]{DexMV}
Yuzhe Qin, Yueh-Hua Wu, Shaowei Liu, Hanwen Jiang, Ruihan Yang, Yang Fu, and Xiaolong Wang.
\newblock Dexmv: Imitation learning for dexterous manipulation from human videos.
\newblock In \emph{Proc. European Conf. on Computer Vision (ECCV)}, pages 570--587, 2022.

\bibitem[Ren et~al.(2026)Ren, Jiang, Yang, Jia, Jiang, Li, Yao, Lin, Shen, Bing, Long, and Cao]{C2Dex}
Jie Ren, Zhehao Jiang, Yinhong Yang, Haorui Jia, Han Jiang, Ben Li, Yao Yao, Cheng Lin, Qiu Shen, Zhenshan Bing, Xiao-Xiao Long, and Xun Cao.
\newblock C2dex: Contact-consistent reconstruction and retargeting for dexterous manipulation from monocular video.
\newblock \emph{arXiv preprint arXiv:2608.07045}, 2026.

\bibitem[Shen et~al.(2024)Shen, Pi, Xia, Cen, Peng, Hu, Bao, Hu, and Zhou]{gvhmr}
Zehong Shen, Huaijin Pi, Yan Xia, Zhi Cen, Sida Peng, Zechen Hu, Hujun Bao, Ruizhen Hu, and Xiaowei Zhou.
\newblock World-grounded human motion recovery via gravity-view coordinates.
\newblock In \emph{SIGGRAPH Asia Conference Proceedings}, 2024.

\bibitem[Shi et~al.(2026)Shi, Wen, Han, Guo, Hu, Welte, Peng, Stiefelhagen, and Rayyes]{HOWTransfer}
Yitian Shi, Di~Wen, Zhengqi Han, Zicheng Guo, Yu~Hu, Edgar Welte, Kunyu Peng, Rainer Stiefelhagen, and Rania Rayyes.
\newblock Hand-centric human-to-robot trajectory transfer from video demonstrations via object category-agnostic temporal localization.
\newblock \emph{arXiv preprint arXiv:2606.10743}, 2026.

\bibitem[Sun et~al.(2026)Sun, Shen, Zhang, Feng, Wang, Xiangli, Jin, and Liu]{DexWeave}
Naichuan Sun, Haotian Shen, Yizhang Zhang, Luying Feng, Haoze Wang, Yuanbo Xiangli, Yaochu Jin, and Peidong Liu.
\newblock Dexweave: Learning dexterous humanoid loco-manipulation from human demonstrations.
\newblock \emph{arXiv preprint arXiv:2609.34724}, 2026.

\bibitem[Tessler et~al.(2025)Tessler, Jiang, Coumans, Luo, Chechik, and Peng]{MaskedManipulator}
Chen Tessler, Yifeng Jiang, Erwin Coumans, Zhengyi Luo, Gal Chechik, and Xue~Bin Peng.
\newblock Maskedmanipulator: Versatile whole-body manipulation.
\newblock In \emph{ACM SIGGRAPH Asia 2025 Conference Proceedings}, 2025.

\bibitem[Wan et~al.(2025)Wan, Wang, Ai, Wen, Mao, Xie, Chen, Yu, Zhao, Yang, et~al.]{wan}
Team Wan, Ang Wang, Baole Ai, Bin Wen, Chaojie Mao, Chen-Wei Xie, Di~Chen, Feiwu Yu, Haiming Zhao, Jianxiao Yang, et~al.
\newblock Wan: Open and advanced large-scale video generative models.
\newblock \emph{arXiv preprint arXiv:2503.20314}, 2025.

\bibitem[Wang et~al.(2023)Wang, Lin, Zeng, Luo, Zhang, and Zhang]{PhysHOI}
Yinhuai Wang, Jing Lin, Ailing Zeng, Zhengyi Luo, Jian Zhang, and Lei Zhang.
\newblock Physhoi: Physics-based imitation of dynamic human-object interaction.
\newblock \emph{arXiv preprint arXiv:2312.04393}, 2023.

\bibitem[Wang et~al.(2025)Wang, Zhao, Yu, Tsui, Zeng, Lin, Luo, Yu, Li, Chen, Zhang, Zhang, and Tan]{SkillMimic}
Yinhuai Wang, Qihan Zhao, Runyi Yu, Hok~Wai Tsui, Ailing Zeng, Jing Lin, Zhengyi Luo, Jiwen Yu, Xiu Li, Qifeng Chen, Jian Zhang, Lei Zhang, and Ping Tan.
\newblock Skillmimic: Learning basketball interaction skills from demonstrations.
\newblock In \emph{Proceedings of the Computer Vision and Pattern Recognition Conference (CVPR)}, pages 17540--17549, June 2025.

\bibitem[Wang et~al.(2026{\natexlab{a}})Wang, Zhao, Lau, Yu, Tsui, Chen, Wang, Pang, and Tan]{HumanX}
Yinhuai Wang, Qihan Zhao, Yuen~Fui Lau, Runyi Yu, Hok~Wai Tsui, Qifeng Chen, Jingbo Wang, Jiangmiao Pang, and Ping Tan.
\newblock {HumanX}: Toward agile and generalizable humanoid interaction skills from human videos.
\newblock In \emph{Conference on Robot Learning (CoRL)}, 2026{\natexlab{a}}.

\bibitem[Wang et~al.(2026{\natexlab{b}})Wang, Wu, Abbeel, Duan, Malik, Sferrazza, Liu, Shi, and Kanazawa]{PRISM}
Zihan Wang, Zhen Wu, Pieter Abbeel, Rocky Duan, Jitendra Malik, Carmelo Sferrazza, C~Karen Liu, Guanya Shi, and Angjoo Kanazawa.
\newblock Counterfactual video generation enables scalable humanoid loco-manipulation.
\newblock In \emph{Conference on Robot Learning (CoRL)}, 2026{\natexlab{b}}.
\newblock \doi{10.48550/arXiv.2609.38172}.

\bibitem[Wen et~al.(2025)Wen, Lu, Wang, Wan, Zhou, Liang, Liu, Xiao, Liu, and Li]{4DHOISolver}
Boran Wen, Ye~Lu, Sirui Wang, Keyan Wan, Jiahong Zhou, Junxuan Liang, Xinpeng Liu, Bang Xiao, Ruiyang Liu, and Yong-Lu Li.
\newblock Efficient and scalable monocular human-object interaction motion reconstruction.
\newblock \emph{arXiv preprint arXiv:2512.00960}, 2025.

\bibitem[Wen et~al.(2024)Wen, Yang, Kautz, and Birchfield]{FoundationPose}
Bowen Wen, Wei Yang, Jan Kautz, and Stan Birchfield.
\newblock Foundationpose: Unified 6d pose estimation and tracking of novel objects.
\newblock In \emph{Proceedings of the IEEE/CVF Conference on Computer Vision and Pattern Recognition (CVPR)}, pages 17868--17879, June 2024.

\bibitem[Weng et~al.(2025)Weng, Li, Sobanbabu, Wang, Luo, He, Ramanan, and Shi]{HDMI}
Haoyang Weng, Yitang Li, Nikhil Sobanbabu, Zihan Wang, Zhengyi Luo, Tairan He, Deva Ramanan, and Guanya Shi.
\newblock {HDMI}: Learning interactive humanoid whole-body control from human videos.
\newblock \emph{arXiv preprint arXiv:2509.16757}, 2025.

\bibitem[Wu et~al.(2026)Wu, Kong, Chen, Yu, Ye, Li, Wang, and Dong]{Sugar}
Tianshu Wu, Xiangqi Kong, Yue Chen, Qize Yu, Hang Ye, Jia Li, Yizhou Wang, and Hao Dong.
\newblock Sugar: A scalable human-video-driven generalizable humanoid loco-manipulation learning framework.
\newblock In \emph{Advances in Neural Information Processing Systems (NeurIPS)}, 2026.

\bibitem[Xie et~al.(2026{\natexlab{a}})Xie, Zhang, Park, Wang, Wen, Li, Li, Ben, Weng, Ye, Minor, Wang, Jiang, Fidler, Kautz, Fan, Zhu, Luo, Iqbal, and Yuan]{GRAIL}
Tianyi Xie, Haotian Zhang, Jinhyung Park, Zi~Wang, Bowen Wen, Jiefeng Li, Xueting Li, Qingwei Ben, Haoyang Weng, Yufei Ye, David Minor, Tingwu Wang, Chenfanfu Jiang, Sanja Fidler, Jan Kautz, Linxi Fan, Yuke Zhu, Zhengyi Luo, Umar Iqbal, and Ye~Yuan.
\newblock {GRAIL}: Generating humanoid loco-manipulation from world models.
\newblock In \emph{Conference on Robot Learning (CoRL)}, 2026{\natexlab{a}}.

\bibitem[Xie et~al.(2026{\natexlab{b}})Xie, Wen, Chang, Rabeti, Li, Yuan, Pons-Moll, and Birchfield]{CARI4D}
Xianghui Xie, Bowen Wen, Yan Chang, Hesam Rabeti, Jiefeng Li, Ye~Yuan, Gerard Pons-Moll, and Stan Birchfield.
\newblock {CARI4D}: Category agnostic 4d reconstruction of human-object interaction.
\newblock In \emph{Proceedings of the IEEE/CVF Conference on Computer Vision and Pattern Recognition (CVPR)}, pages 14006--14016, June 2026{\natexlab{b}}.

\bibitem[Yang et~al.(2026)Yang, Xie, Liang, Tian, Zeng, Lin, and Pang]{yang2026ultradexgrasp}
Sizhe Yang, Yiman Xie, Zhixuan Liang, Yang Tian, Jia Zeng, Dahua Lin, and Jiangmiao Pang.
\newblock Ultradexgrasp: Learning universal dexterous grasping for bimanual robots with synthetic data.
\newblock In \emph{Proc. IEEE Int. Conf. on Robotics and Automation (ICRA)}, 2026.

\bibitem[Yu et~al.(2025)Yu, Wang, Zhao, Tsui, Wang, Tan, and Chen]{SkillMimic-V2}
Runyi Yu, Yinhuai Wang, Qihan Zhao, Hok~Wai Tsui, Jingbo Wang, Ping Tan, and Qifeng Chen.
\newblock {SkillMimic-V2}: Learning robust and generalizable interaction skills from sparse and noisy demonstrations.
\newblock In \emph{Proc. ACM SIGGRAPH Conference Papers}, 2025.
\newblock \doi{10.1145/3721238.3730640}.

\bibitem[Yu et~al.(2026{\natexlab{a}})Yu, Lin, Ma, Wang, Luo, Ji, Wang, Wang, Zhang, Tan, Wu, Dai, Chen, and Han]{OmniContact}
Runyi Yu, Xiaoyi Lin, Ji~Ma, Yinhuai Wang, Koukou Luo, Jiahao Ji, Huayi Wang, Wenjia Wang, Runhan Zhang, Ping Tan, Ting Wu, Ruoli Dai, Qifeng Chen, and Lei Han.
\newblock Omnicontact: Chaining meta-skills via contact flow for generalizable humanoid loco-manipulation.
\newblock In \emph{Conference on Robot Learning (CoRL)}, 2026{\natexlab{a}}.

\bibitem[Yu et~al.(2026{\natexlab{b}})Yu, Lin, Tsui, Wang, Peng, Zhang, Zhao, Fan, Li, Song, Wang, Chen, and Tan]{HOT}
Runyi Yu, Xiaoyi Lin, Hok~Wai Tsui, Yinhuai Wang, Zhijie Peng, Hui Zhang, Qihan Zhao, Ke~Fan, Miao Li, Jie Song, Jingbo Wang, Qifeng Chen, and Ping Tan.
\newblock Learning generalizable hand-object tracking control without human demonstrations.
\newblock In \emph{Advances in Neural Information Processing Systems (NeurIPS)}, 2026{\natexlab{b}}.

\bibitem[Yu et~al.(2026{\natexlab{c}})Yu, Kim, and Cho]{WristMimic}
Wongyun Yu, Youngwoon Kim, and Minsu Cho.
\newblock Wristmimic: Full-body humanoid control with wrist-guided manipulation.
\newblock In \emph{European Conference on Computer Vision (ECCV)}, 2026{\natexlab{c}}.

\bibitem[Zhang et~al.(2026)Zhang, Xu, Li, Bian, Nandi, Zhang, Liu, Li, Iqbal, Wang, and Gui]{InterMimicGen}
Yucheng Zhang, Sirui Xu, Jinhong Li, Liuyu Bian, Anatulya Nandi, Derek Zhang, Xiangchen Liu, Xueting Li, Umar Iqbal, Yu-Xiong Wang, and Liang-Yan Gui.
\newblock Intermimicgen: Scaling humanoid loco-manipulation through self-evolving motion imitation.
\newblock \emph{arXiv preprint arXiv:2610.06850}, 2026.

\end{thebibliography}
\end{document}